\pdfoutput=1

\documentclass[letterpaper, 10 pt, conference]{ieeeconf}  %
\IEEEoverridecommandlockouts                              %

\usepackage[left=20mm, right=20mm, top=20mm, bottom=20mm]{geometry}

\usepackage{graphics} %
\usepackage{epsfig} %
\usepackage{mathptmx} %
\usepackage{times} %
\usepackage{amsmath}
\usepackage{amssymb}

\usepackage{caption}
\usepackage{subcaption}

\makeatletter
\let\NAT@parse\undefined
\makeatother

\usepackage{cite}

\usepackage{hyperref}
\hypersetup{
    colorlinks=true,
    citecolor=black,
    linkcolor=black,
    urlcolor=blue
}

\usepackage{mathtools}
\usepackage{cleveref}
\crefname{figure}{Fig.}{Figs.}
\Crefname{figure}{Figure}{Figures}

\usepackage{graphicx}

\usepackage[font=footnotesize]{caption}

\usepackage{wrapfig}
\usepackage{stfloats}
\usepackage{gensymb}
\usepackage{array}
\usepackage{booktabs}
\usepackage{multirow}

\title{\LARGE \bf
De-Bypassing Inverse Dynamics for Transfemoral Amputee Gait Prediction: A Pilot Study
}

\author{Saar Nitecki$^{1*}$, Elad Siman Tov$^{1*}$, Maria Dahmosh$^{1*}$, and Nili E. Krausz$^{1}$
\thanks{This work was supported in part by the Israel Science Foundation Grant 2937/24 and the Z. Welner Fund.}%
\thanks{$^{*}$Equal contribution.}%
\thanks{$^{1}$S. Nitecki, E. Siman Tov, M. Dahmosh, and N. E. Krausz are with the Faculty of Mechanical Engineering,
        Technion – Israel Institute of Technology, 32000 Haifa, Israel.
        Corresponding author: {\tt\small nili.krausz@technion.ac.il}}%
}

\begin{document}

\maketitle
\thispagestyle{empty}
\pagestyle{empty}

\begin{abstract}

Bypass sockets allow able-bodied participants to test transfemoral prostheses, but the intact shank and foot and the bypass frame add mass and inertia whose effect on joint moments has not been quantified. We developed a sagittal-plane inverse dynamics model to evaluate the effect of adding or removing the bypass masses while keeping the whole-body residual unchanged. The model was validated and shown to reproduce the published joint moments of 18 transfemoral (TF) amputees. Adding a virtual bypass to these data increased the ipsilateral hip extension moment in late swing by up to 79\,\% of its peak and also changed the contralateral moments. In a pilot, one able-bodied participant walked on a bypass with a microprocessor knee with nine added-mass and knee-height conditions. The added mass resulted in increased vertical GRF across all knee heights, while little effect on residual was found, supporting our use of the model. Removing the bypass masses from the pilot data shifted all ipsilateral joint moments toward TF gait, most strongly at the knee ($r^2$ 0.83 to 0.94). However, the hip remained closest to TF amputees using handrails and to able-bodied gait, and the contralateral moments moved away from all references. Our novel De-Bypassing method corrects the mechanics of the bypass to enable improved comparison with TF gait for evaluation of prosthetic limbs.

\end{abstract}

\section{Introduction}
\label{sec:introduction}

Transfemoral amputees face a widespread range of biomechanical challenges, including elevated metabolic cost \cite{van2019metabolic} and hip compensations due to the altered mechanics of prosthesis \cite{elery_effects_2020,hagberg2005socket}. Much ongoing research focuses on the development of powered knee-ankle prostheses \cite{tran_lightweight_2022, azocar2020design, lawson2014robotic}, better control systems for these prostheses \cite{gregg_virtual_2014,t_kevin_best_data-driven_2023}, and an improved understanding of the biomechanical challenges of gait for these individuals \cite{harandi2020gait}. Throughout the development process it is common practice to use a bypass socket. Bypass sockets, also referred to as able-bodied adapters or prosthesis simulators, are widely used in the development and evaluation of both upper limb \cite{musolf2021analysis,hansen2022multi,hallworth2020modular} and lower limb prostheses \cite{de2026open,neelen2026state}. These devices allow able-bodied individuals to walk with a prosthetic leg, providing a practical means of testing novel hardware and control strategies when  participation of individuals with limb loss is challenging.

Bypass testing has been employed extensively in the development of powered knee and knee–ankle prostheses for above-knee amputees \cite{sup_design_2008, elery_effects_2020,plauche2016haptic} and has motivated the development of open-source bypass socket designs to facilitate broader research use \cite{oberg2021design}. However, bypass sockets present substantial alterations to the dynamics of the human–prosthesis system as compared to transfemoral amputee gait \cite{kobayashi2024transfemoral}, complicating the interpretation and reporting of experimental results. In particular, the bypass socket does not resolve the issue of the added mass and inertia due to the intact biological limb. It has been shown that alterations to the mass and inertia of an above knee prosthetic limb can have a significant effect on the hip and knee powers and moments \cite{narang_2016}, however a comparable effect of the added mass and inertia of an intact limb during bypass gait has not been fully studied, to the best of our knowledge. This makes it challenging to disentangle the effect of a given device design, the specific controller-induced behavior, and the contribution of the altered dynamics of a bypass socket.

While bypass sockets are widely used to test prosthetic legs, including throughout the design process, results obtained with them are rarely reported \cite{kobayashi2024transfemoral}. This matters because research with amputee participants carries substantial practical burdens including heightened safety concerns, and the need for custom socket fabrication or prosthetist supervision. Above-knee amputee gait is also highly variable between individuals \cite{lamoth2010variability}, reflecting differences in residual limb physiology. For many scientific and engineering questions it is therefore difficult to control for variables such as time since amputation or differences between participants' everyday prostheses, while these variables are far more easily held constant during bypass gait. If the biomechanical alterations introduced by the intact limb could be better accounted for, bypass testing could serve as a more rigorous and accessible tool for prosthesis research and development.

The goal of this work is to quantify and correct the biomechanical alterations caused by walking on a bypass socket. We developed a 2D sagittal-plane inverse dynamics model, which we then validated on an open TF dataset. We then used our model to estimate how a bypass would change the joint moments of TF amputees, by adding the mass and inertia of a virtual bypass and the intact limb to our model. We then compared data from a single-subject pilot bypass experiment, to assess the similarity of bypass and TF gait. We also removed the bypass masses from the pilot data to assess whether the corrected moments resemble those of TF amputees and where they remain closer to able-bodied gait. Finally, we concluded that our novel approach, which we will refer to as the De-Bypass method, enabled a more refined estimate of TF gait, which can benefit further research and development in prosthetics.

\section{Methods}
In this work, we developed a sagittal-plane inverse dynamics model (\cref{fig:bp_id_model}) that includes the mass and inertia of the retained intact limb and of the bypass frame (\cref{fig:frame_parameters}). We validated the model on an open transfemoral amputee (TF) dataset~\cite{hood2020kinematic} and used it to add a virtual bypass to the TF data with the kinematics unchanged, while keeping the solution dynamically consistent. We then used a pilot bypass experiment to test the model's assumption that added mass is accounted for by the ground reaction forces, and to remove the bypass masses from the measured data, comparing the result with TF and able-bodied (AB)~\cite{reznick_lower-limb_2021} reference data.

\subsection{Sagittal Plane Model}\label{sec:model}
\begin{figure}[h]
    \centering
    \includegraphics[width=0.75\linewidth]{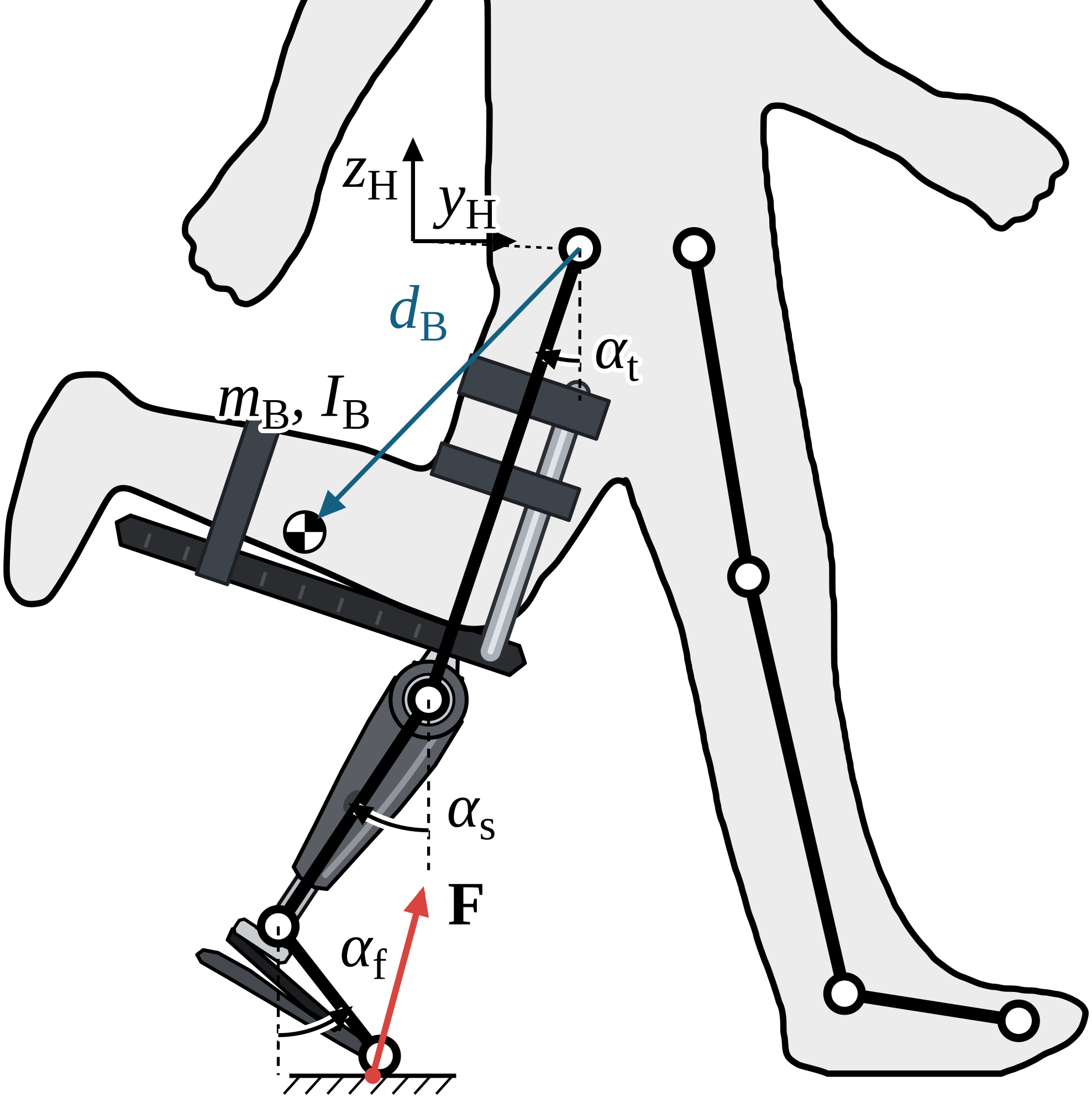}
    \caption{Lower limb sagittal plane model of an able bodied subject walking on a bypass. The elevation angles $\alpha_t,\alpha_s,\alpha_f$ are used, as well as the combined bypass frame inertial parameters $m_B,I_B,d_B$. \textbf{F} denotes the GRF.}
    \label{fig:bp_id_model}
\end{figure}

We modeled each leg as a sagittal chain of thigh, shank and foot, which closely approximates three-dimensional inverse dynamics in walking~\cite{alkjaer_comparison_2001}. Segment masses, centers of mass and inertias followed Plug-in Gait (Dempster anthropometry)~\cite{winter_biomechanics_1991, vicon_plug_in_gait, leboeuf2019conventional}. The prosthesis was modeled as a shank and a foot that was experimentally weighed to obtain the mass; for the TF dataset, whose prosthesis masses are not reported~\cite{hood2020kinematic}, typical values were assumed.
We used a custom sagittal model (\cref{fig:bp_id_model}) rather than commercial or open-source tools (e.g., Visual3D, OpenSim) because its closed-form treatment of the bypass differentiates the bypass contribution exactly from the rest of the joint moments, so it can be recomputed for any mass, location and knee offset readily. This allowed us to modify our model to incorporate added mass and segment length from experimental conditions and to compute a sensitivity analysis for given parameters in the model. To ensure similarity with standard tools, we validated the model against the published Visual3D joint moments of a TF dataset~\cite{hood2020kinematic}.

Segment orientations were computed as elevation angles for the thigh, shank and foot ($\alpha_t,\alpha_s,\alpha_f$), for analysis beyond the scope of this work. Motivated by theories that human limb motion is controlled in global rather than joint coordinates \cite{borghese_kinematic_1996, barliya_human_2024} and recent work relating these concepts with powered prosthetic controls \cite{krausz_asymmetric_2023, siman_tov_extending_2026} we selected the use of elevation angles. For ease of comparison with existing prosthetic studies, results are reported in joint space.
Joint moments were computed by bottom-up Newton--Euler inverse dynamics over the foot, shank and thigh segments, from the ground reaction force (GRF) and center of pressure (CoP)  \cite{winter_biomechanics_1991}.

\begin{figure}[h]
    \centering
    \includegraphics[width=0.75\linewidth]{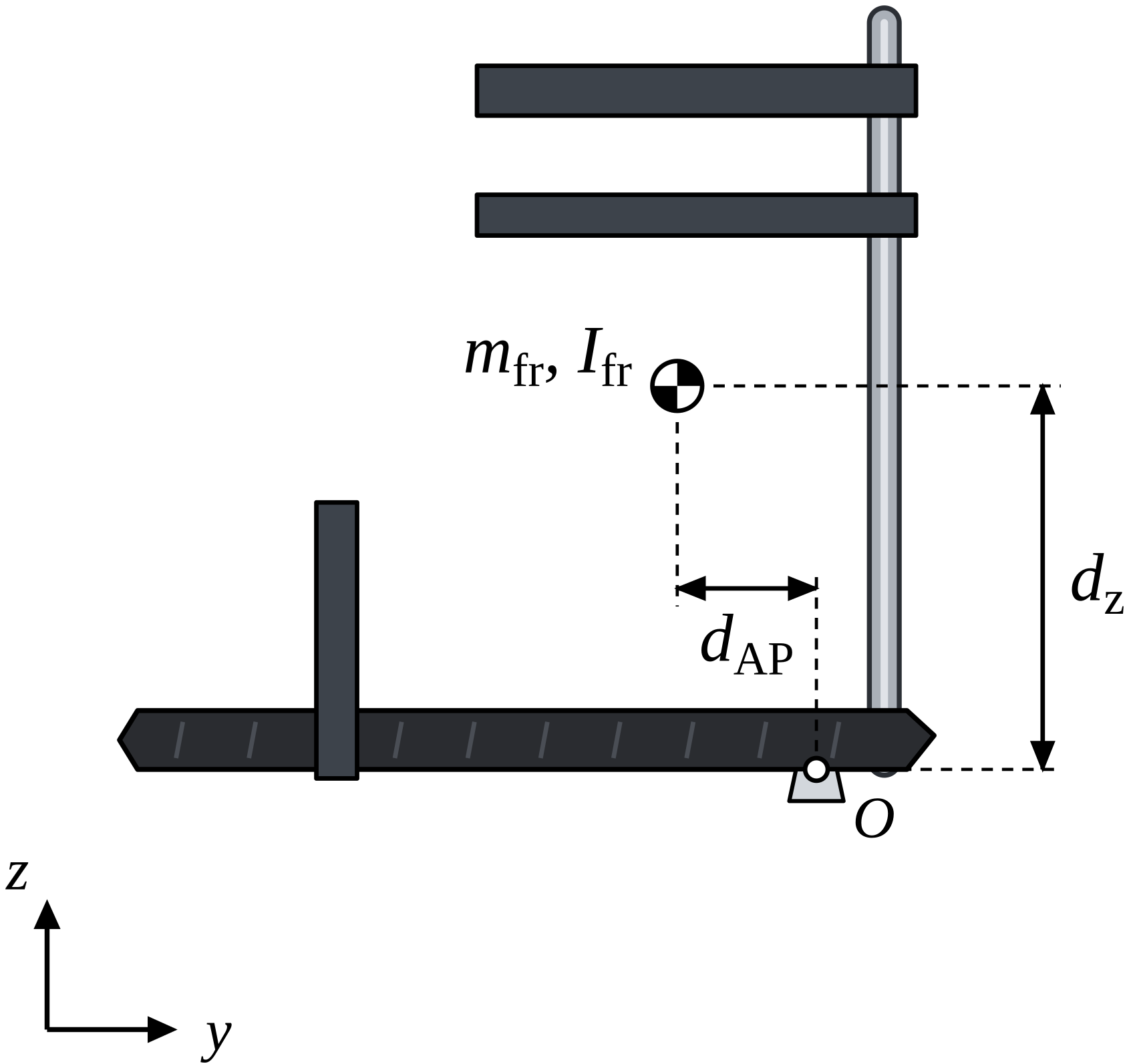}
    \caption{The Bypass frame inertial parameters $m_{fr},I_{fr},d_{AP},d_z$ as used in the model.}
    \label{fig:frame_parameters}
\end{figure}

The bypass frame was weighed ($m_{fr} = 2.07$\,kg); its center-of-mass offsets ($d_z = 113$\,mm, $d_{AP} = 41$\,mm) with respect to the interface point ($O$) and inertia ($I_{fr} = 0.05$\,kg$\cdot$m$^2$) were estimated from in-lab measurements (\Cref{fig:frame_parameters}).
The model assumes a combined limb and bypass frame inertial parameters, denoted as $m_B,I_B,d_B$, assuming the thigh and shank on the bypass side are rigidly coupled to the bypass frame (see \Cref{fig:bp_id_model}).

\subsection{Compensation for Bypass Effects}\label{sec:compensation}

The strapped shank and foot, frame and added mass were modeled as additional rigid bodies connected to the ipsilateral thigh, which we will refer to as the bypass masses. Since kinematics and GRF over-determine the body, inverse dynamics leaves a whole-body residual force and moment~\cite{kuo1998least, hicks2015model}, which in our setting also contains any external support. When masses are added to or removed from measured data with the kinematics unchanged, either the GRF and CoP or the residual must change. We kept the residual unchanged (see \cref{fig:Fig3_GRF_mass}) and assigned the loads of the changed bypass masses $\mathcal{B}$ to the feet,
\begin{equation}
\Delta\mathbf{F}_k = \pm w_k \sum_{b\in\mathcal{B}} m_b(\mathbf{a}_b + g\,\mathbf{e}_z), \quad
\end{equation}
\begin{equation}
\Delta M_k = \pm w_k \sum_{b\in\mathcal{B}} \left[\mathbf{r}_b \times m_b(\mathbf{a}_b + g\,\mathbf{e}_z) + I_b\,\alpha_b\right],
\label{eq:sameResidual}
\end{equation}
where $w_k = F_{z,k}/\sum_j F_{z,j}$ is the share of foot $k$ in the measured vertical GRF (+ adding, $-$ removing), and each CoP was then recomputed from the new moment. Keeping the GRF and CoP unchanged instead was computed for comparison. Moments were normalized by body weight and leg length (BW$\cdot$LL)~\cite{hof_scaling_1996}.

\begin{figure}
    \centering
    \includegraphics[width=0.75\linewidth]{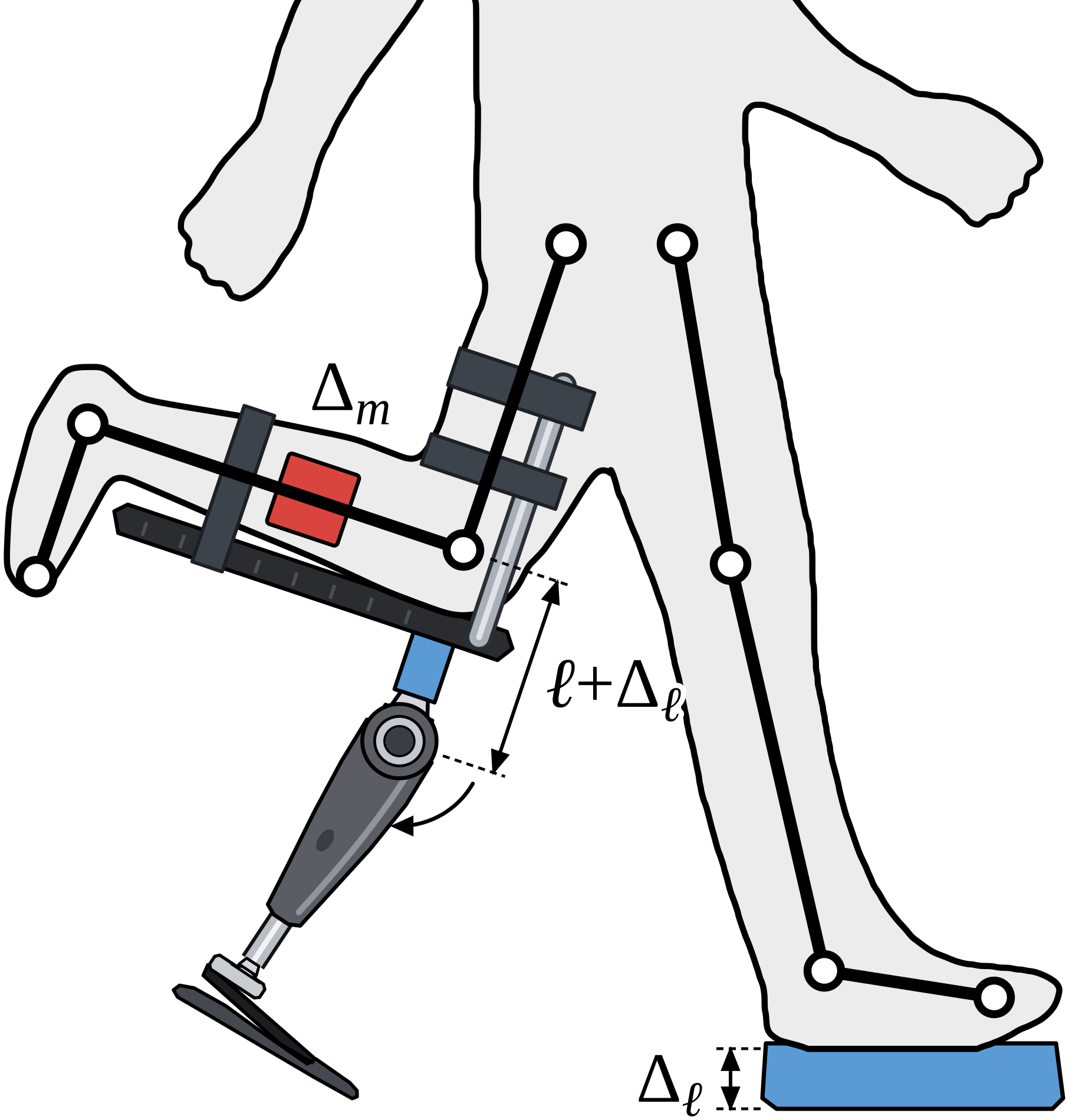}
    \caption{Experiment setup. Able bodied subject on a Bypass adapter with the Genium X4 prosthesis and the Ottobock LP Triton foot, with added mass ($\Delta_m$) to the shank and added height ($\Delta_\ell$). }
    \label{fig:methods_experiment}
\end{figure}

\subsection{Experimental Data Collection}\label{sec:methods_experiment}
\begin{figure}[h]
    \centering
    \begin{subfigure}[t]{0.23\textwidth}
        \centering
        \includegraphics[width=\linewidth,height=4.75cm,keepaspectratio]{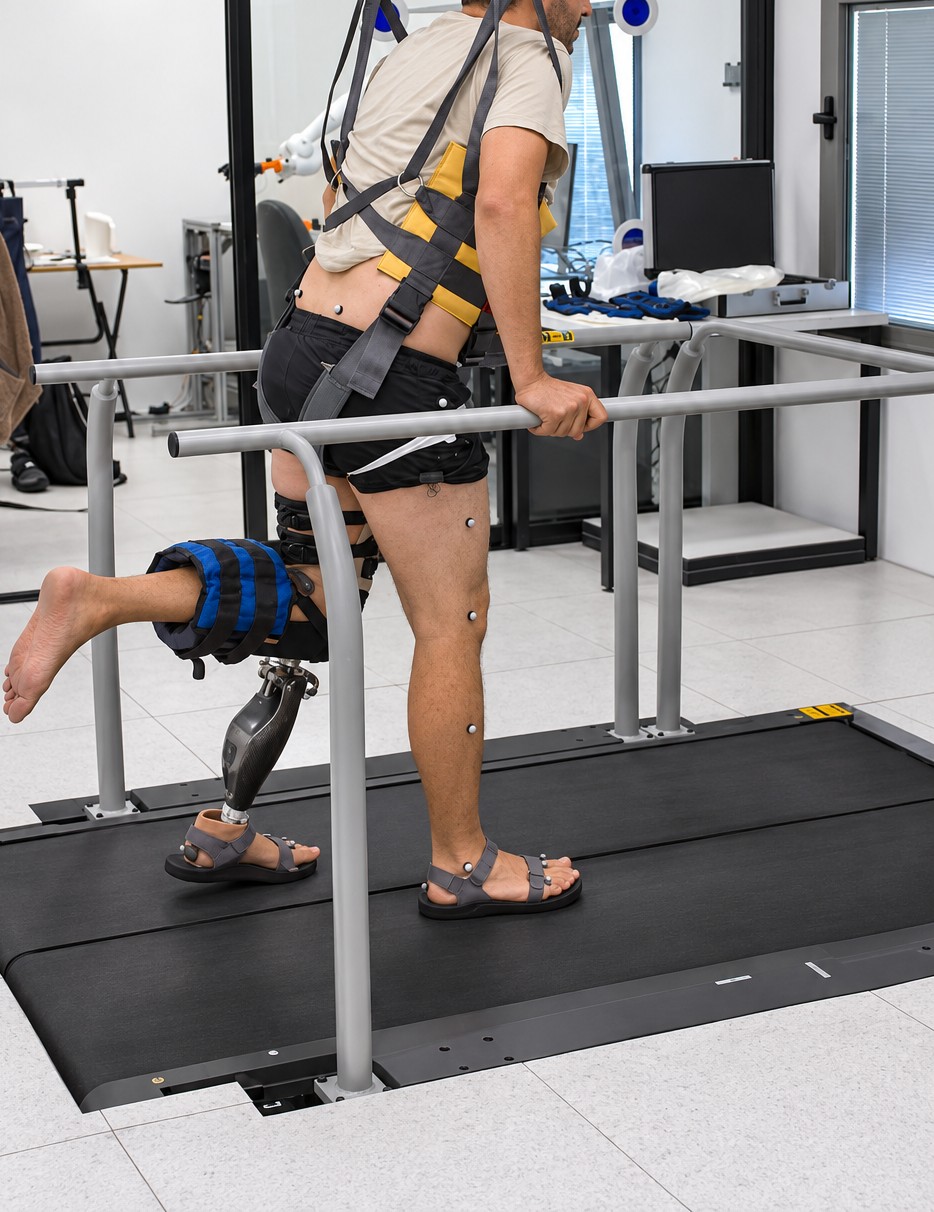}
        \caption{Subject walking on bypass socket, side view, with added mass $\Delta_m$}
        \label{fig:bp-h3-side}
    \end{subfigure}%
    \hfill
    \begin{subfigure}[t]{0.23\textwidth}
        \centering
        \includegraphics[width=\linewidth,height=4.75cm,keepaspectratio]{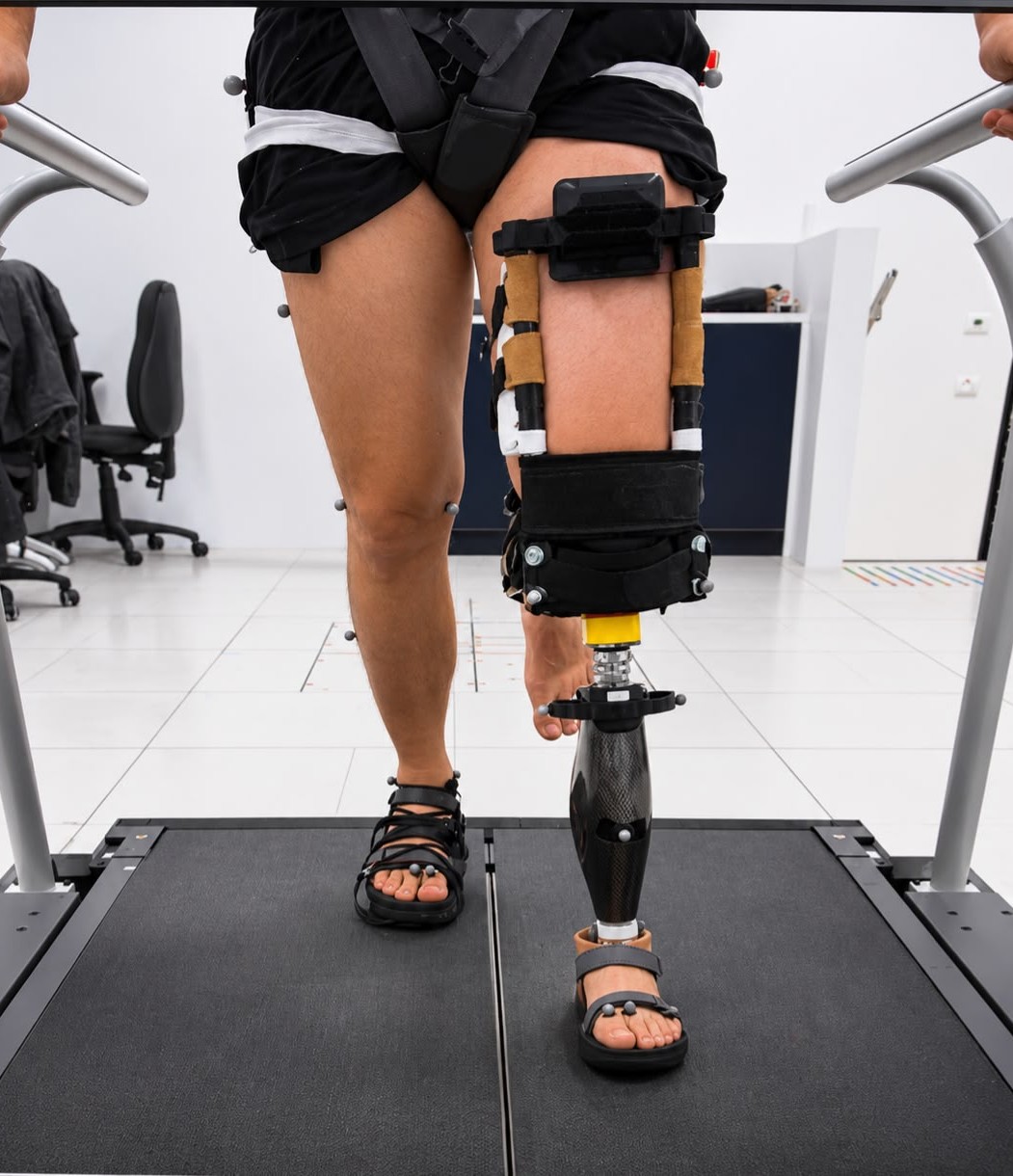}
        \caption{Subject walking on bypass socket, front view, with added lift and height $\Delta_\ell$}
        \label{fig:bp-h1-front}
    \end{subfigure}
    \caption{Experimental data collection of bypass socket gait trials.}
    \label{fig:bypass-socket}
\end{figure}

\paragraph{Participant and Prosthetic Setup}
A pilot experiment was conducted with a single able-bodied participant ($180$\,cm, $92$\,kg) with no reported history of neurological, musculoskeletal, or orthopedic conditions that affect gait. All experimental procedures were approved by the Technion Institutional Review Board (IRB No. 220-2025). To simulate unilateral transfemoral prosthetic walking, a left-sided above-knee bypass system was developed by modifying a commercially available hands-free lower-limb support device, with reference to the University of Utah's U-Build Leg bypass design \cite{ubuildleg}. The bypass was customized with a low-profile metal mounting plate incorporating a standard prosthetic pyramid connection to reduce weight and offsets of the knee joint center, and to accommodate a microprocessor-controlled prosthetic knee (Genium X4, Ottobock, Germany) and a prosthetic foot (Triton Low Profile, Ottobock, Germany). The initial prosthetic alignment was performed by a certified prosthetist following Ottobock's recommendations, and the same alignment procedure was followed for subsequent configurations. During walking, the subject's biological left knee remained in a flexed position, with the shank secured to the bypass frame and elevated above the ground (\Cref{fig:bypass-socket}).

\begin{figure}[h]
    \centering
    \includegraphics[width=0.45\linewidth]{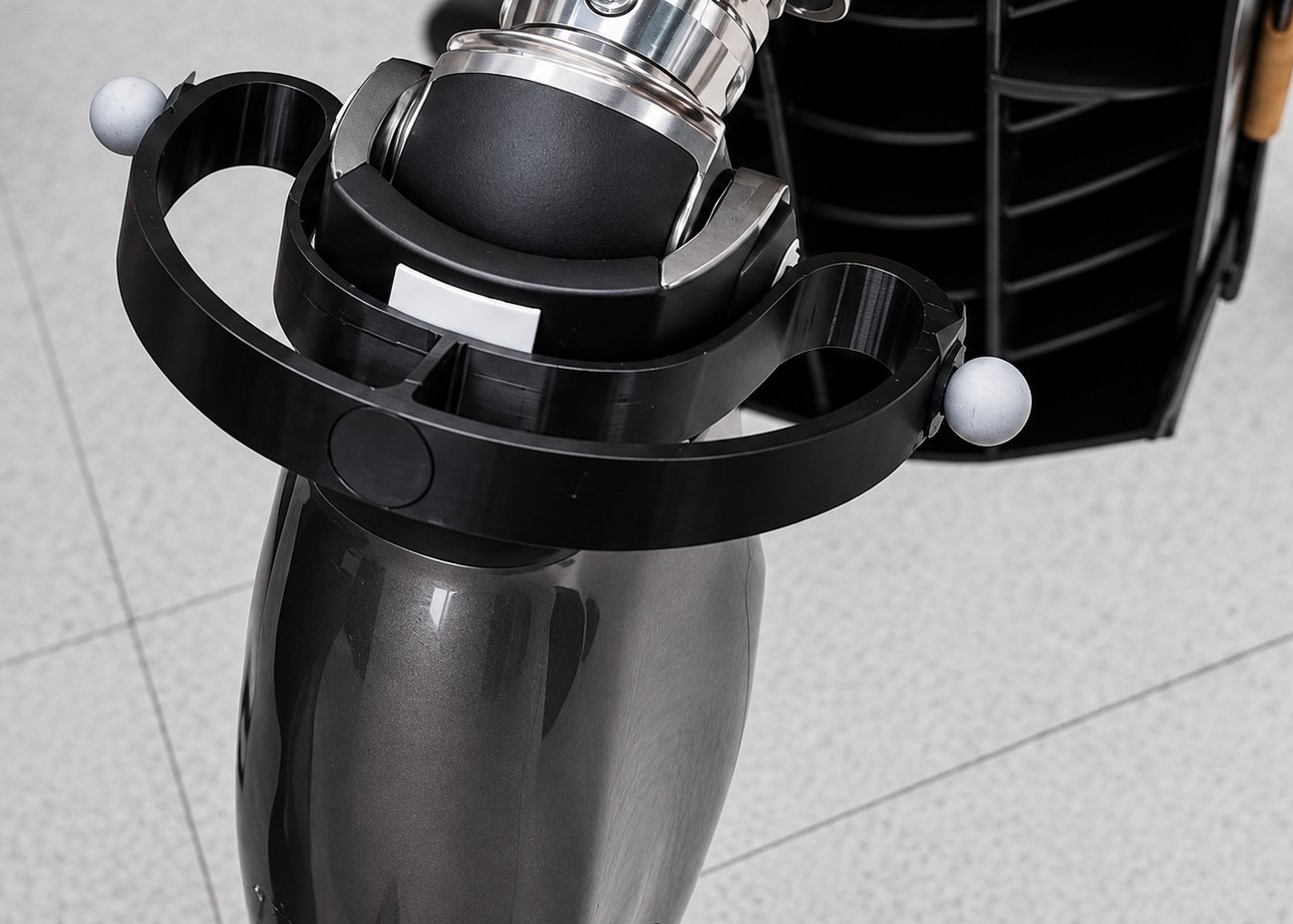}
    \caption{Custom 3D printed jig was used to identify the mechanical knee joint center of the prosthesis for precise marker placement on the prosthesis.}
    \label{fig:knee_jig}
\end{figure}

\paragraph{Experimental Conditions} Two mechanical parameters were varied: prosthetic knee height and added mass (\cref{fig:methods_experiment}). The height of the knee was adjusted using spacers of two different thicknesses (27 and 47 mm) positioned beneath the pyramid adapter connecting the bypass frame to the prosthetic knee, preserving the relative alignment between the prosthetic knee and foot. An adjustable shoe lift (AliMed, USA) was applied to the contralateral intact limb to compensate for the resulting leg-length discrepancy and minimize pelvic obliquity during walking.  Additional masses of 1 and 3 kg were attached to the intact shank see \cref{fig:bypass-socket}a at a variable distance from the center of the intact knee joint. A custom jig was used to identify the mechanical knee joint center of the prosthesis and guide the placement of motion capture markers along the knee's rotational axis (see \Cref{fig:knee_jig}). Nine treadmill walking trials were conducted under different mechanical configurations. Additionally, three static calibration trials were recorded, one for each prosthetic knee height, to account for changes in segment geometry and joint center locations.

\paragraph{Data Acquisition} Walking trials were performed on an instrumented split-belt treadmill (Bertec, Inc., Columbus, OH, USA) at a constant speed of 0.6~m/s, which falls within the reported range of self-selected treadmill walking speeds for individuals with transfemoral amputation \cite{starholm2010energy} and has been previously used in biomechanical studies of this population \cite{hood2020kinematic}. The participant wore a safety harness connected to an overhead MilkyWay rail system and a Guldmann GH1 ceiling hoist (Guldmann, Denmark) to prevent falls, and could hold the treadmill handrails. Three-dimensional marker trajectories were recorded at 100 Hz using a Qualisys motion capture system (Qualisys AB, Gothenburg, Sweden), and ground reaction forces were acquired at 1000 Hz from the integrated force plates of the treadmill. A modified Vicon Plug-in Gait lower-body marker set was used, supplemented with greater trochanter, medial knee, and ankle markers for static calibration, and additional markers on the bypass frame and prosthetic components to facilitate identification of the mechanical joint centers and definition of the prosthetic segments for subsequent kinematic and inverse dynamics analyses. Markers were labeled in Qualisys Track Manager (QTM), and rigid bodies were defined to facilitate marker tracking throughout the walking trials.

\subsection{Data Processing and Reference Data}\label{sec:processing}
Marker trajectories and ground reaction forces were low-pass filtered at 6\,Hz (zero-lag fourth-order Butterworth), gait events were detected at a 30\,N vertical force threshold, and strides were normalized to 0--100\,\% of the gait cycle (GC). We refer to the prosthetic (bypass) side as ipsilateral and the intact side as contralateral. In the pilot, the hip joint centers followed Davis et al.~\cite{davis1991gait}, the intact knee and ankle centers followed Plug-in Gait~\cite{vicon_plug_in_gait}, the prosthetic knee center was placed on the mechanical knee axis identified with the custom jig (\Cref{fig:knee_jig}), and the bypass masses were located from markers on the bypass frame. The TF reference was the dataset of Hood et al. (18 participants) where TF subjects walked on passive and microprocessor knees (MPKs) and passive prosthetic feet at 0.6\,m/s. Our bypass subject similarly walked with an MPK and a passive foot at 0.6\,m/s which allowed for comparison with this TF reference. Data was processed from the raw marker and force data with the functional hip and knee centers provided in the dataset~\cite{ehrig2006score}; as the bypass subject used handrails during the trial we also considered the six TF participants who used the handrails as a separate comparison group (TF handrails). The able-bodied (AB) reference was the slowest walking condition of Reznick et al.~\cite{reznick_lower-limb_2021} (10 participants), processed with the same sagittal model.

\subsection{Analyses}\label{sec:analyses}
\begin{figure}[h]
    \centering
    \includegraphics[width=0.75\linewidth]{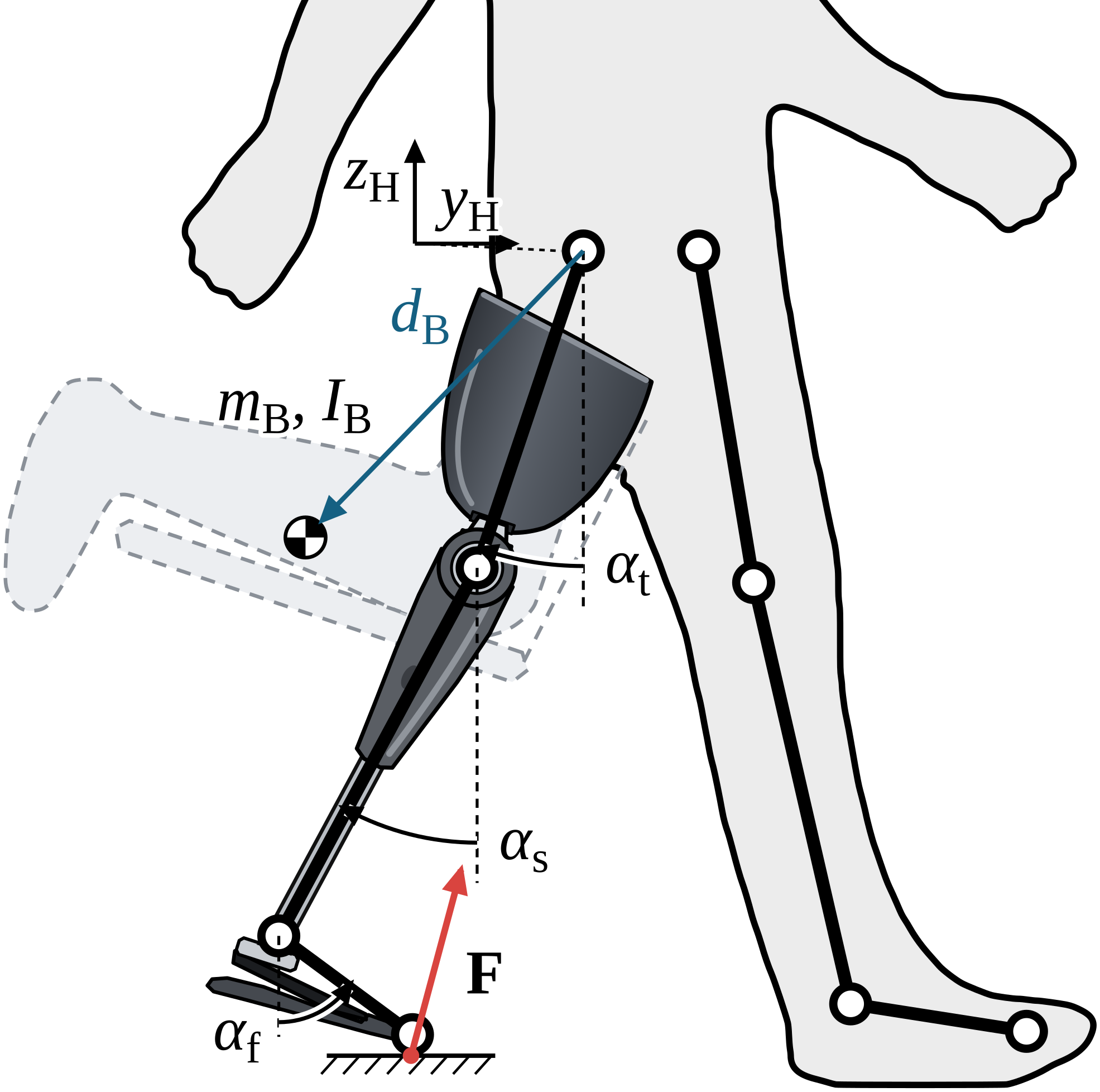}
    \caption{Including a virtual bypass with an intact limb (shank and foot) based on Winter's anthropometric table.}
    \label{fig:tf_bypass_virtual_model}
\end{figure}

First, to validate our model we compared joint moments generated using our model without included bypass masses to the published joint moments of the TF dataset (see \Cref{sec:validation}). Second, we demonstrate the effect of an added virtual bypass (see \Cref{fig:tf_bypass_virtual_model}) for each TF participant, to illustrate the critical effect of bypass masses on joint moments. For the virtual bypass we assumed an unchanged kinematics and the same-residual and adapted the GRF and COP, as in eq~\eqref{eq:sameResidual}, to estimate the effect of a virtual bypass mass including the shank, foot and frame virtually strapped to the thigh with and without 3\,kg of added mass. Third, we evaluated the relationship between calcalated mean vertical GRF and vertical residual force across the added masses and heights for the bypass pilot subject. We computed the regression to find the relationship between the GRF, residual and the added masses and heights, to determine which correction was appropriate for the case of a virtually removed or added bypass.  Finally, to evaluate the similarity between bypass and TF gait, we removed (or "De-Bypassed") the bypass masses from the pilot data (\Cref{sec:model}, prosthetic knee height as measured) and compared the joint moments with the TF, TF-handrails and AB groups. Population results were compared using the joint moments' root-mean-square error (RMSE), the RMSE normalized by the range of the reference curve (NRMSE), and $r^2$.

\section{Results}

\subsection{Model Validation}\label{sec:validation}
\begin{figure*}[t]
    \centering
    \includegraphics[width=0.7\linewidth]{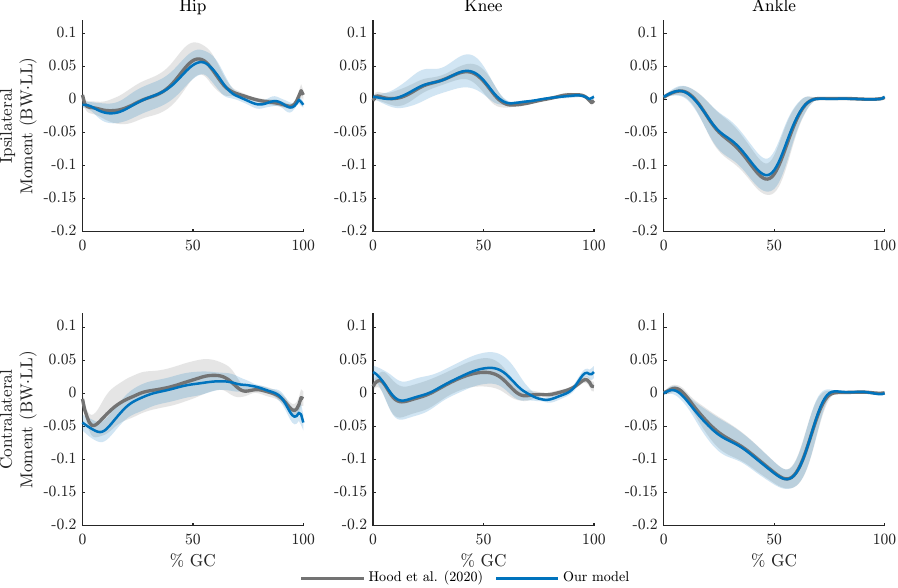}
    \caption{Joint moments of 18 TF amputees~\cite{hood2020kinematic} computed with our sagittal model and published (Visual3D), mean $\pm$ SD. Top: ipsilateral (prosthetic) side; bottom: contralateral side.}
    \label{fig:Fig1_validation}
\end{figure*}

Our sagittal model reproduced the published Visual3D joint moments (\Cref{fig:Fig1_validation}) when applied to the raw marker and force data of the 18 TF amputees~\cite{hood2020kinematic}. Agreement was high on the ipsilateral side (RMSE $\leq 0.005$\,BW$\cdot$LL, NRMSE 2--6\,\%, $r^2 \geq 0.98$), including the ipsilateral hip moment (peak 0.057 vs.\ 0.061\,BW$\cdot$LL), and lowest for the contralateral hip and knee (RMSE 0.011 and 0.007\,BW$\cdot$LL, NRMSE 14 and 16\,\%, $r^2 = 0.89$ and 0.88), with differences concentrated around heel strike and late swing (\Cref{fig:Fig1_validation}).

\subsection{Effect of a Bypass on TF Joint Moments}\label{sec:effectbypass}
\begin{figure*}[t]
    \centering
    \includegraphics[width=0.7\linewidth]{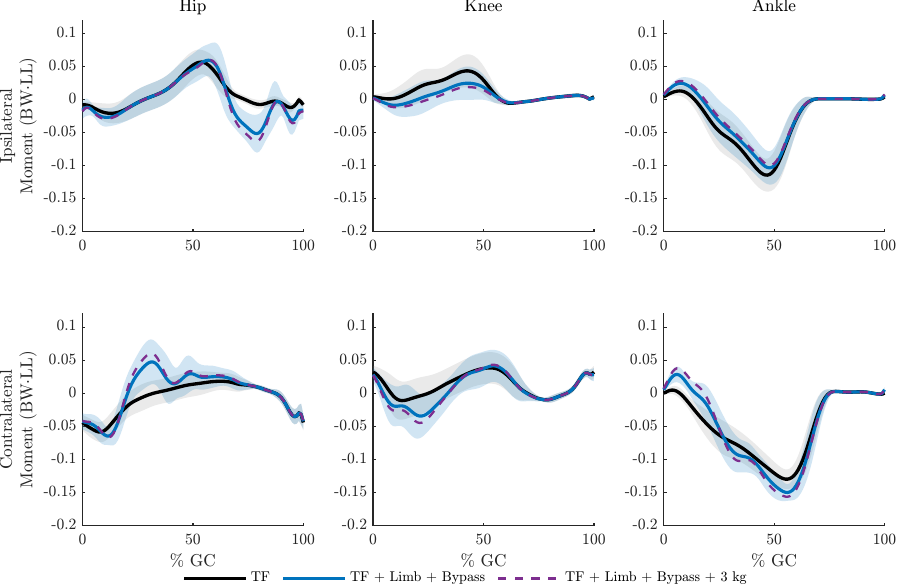}
    \caption{Joint moments of TF amputees~\cite{hood2020kinematic} (mean $\pm$ SD, $n=18$) and with a virtual bypass added at unchanged kinematics using the same-residual rule (\Cref{sec:compensation}), with and without 3\,kg of added mass.}
    \label{fig:Fig2_motivation_TF_plus_bypass}
\end{figure*}

Adding a virtual bypass to the TF data changed the moments of both legs (\Cref{fig:Fig2_motivation_TF_plus_bypass}, \Cref{tab:bypass_effect}). The largest change was an ipsilateral hip extension moment in late swing ($-0.045$\,BW$\cdot$LL at 78\,\% GC, 79\,\% of the TF peak, 6.9 between-subject SD), required to decelerate the heavier thigh and bypass before heel strike. Because the added weight and inertia must be carried by the stance foot, the contralateral moments also changed during ipsilateral swing, most at the hip ($+0.049$\,BW$\cdot$LL, 2.5\,SD), while the ipsilateral knee and ankle changed during stance.

\begin{table}[t]
\centering
\caption{Largest change ($|\Delta|_{max}$) in the TF joint moments with a virtual bypass (same-residual rule; BW$\cdot$LL).}
\label{tab:bypass_effect}
\begin{tabular}{lcccc}
\toprule
Joint & $|\Delta|_{\max}$ & GC [\%] & SD & $|\Delta|_{\max} \,\text{at}\,+3\,kg$\\
\midrule
Ipsi.\ hip     & 0.045 & 78 & \textbf{6.9} & 0.057 \\
Ipsi.\ knee    & 0.019 & 42 & 0.8 & 0.025 \\
Ipsi.\ ankle   & 0.016 & 42 & 0.6 & 0.021 \\
Contra.\ hip   & 0.049 & 31 & \textbf{2.5} & 0.062 \\
Contra.\ knee  & 0.031 & 23 & 1.1 & 0.041 \\
Contra.\ ankle & 0.030 & 18 & 1.6 & 0.044 \\
\bottomrule
\end{tabular}
\end{table}

\subsection{Pilot: Added Mass, GRF and Residual}\label{sec:pilot_results}
\begin{figure}[t]
    \centering
    \includegraphics[width=0.9\linewidth]{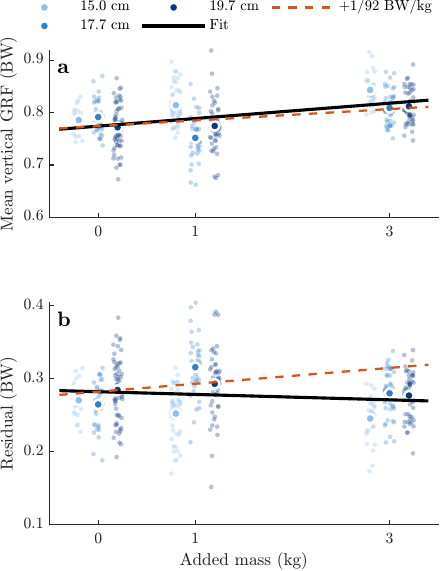}
    \caption{Pilot stride-averaged (a) vertical GRF and (b) vertical residual vs.\ added mass, colored by knee offset (small dots: strides; circles: condition means, shifted horizontally for visibility). Black: fit on added mass with block position as covariate; dashed: slope expected if all added weight is carried by the feet (1/92\,BW per kg).}
    \label{fig:Fig3_GRF_mass}
\end{figure}

In the pilot, the stride-averaged vertical GRF increased with the added mass by 0.0146\,BW per added kg (95\,\% CI 0.0117--0.0176), while it is expected that 0.0109\,BW per added kg would be required if all of the added weight is carried by the feet and was not taken up by the vertical residual ($-0.0037$\,BW per kg, CI $-0.0067$ to $-0.0010$; \Cref{fig:Fig3_GRF_mass}). The GRF increase was similar at the three knee heights set by the spacers (0.010--0.018\,BW per kg, all CIs above zero), and the slopes did not differ between heights. The residual, which here contains the support of the safety harness and handrails, was about 0.27\,BW across conditions.

\subsection{De-Bypassing the Pilot}\label{sec:debypass}
\begin{figure*}[t]
    \centering
    \includegraphics[width=0.8\linewidth]{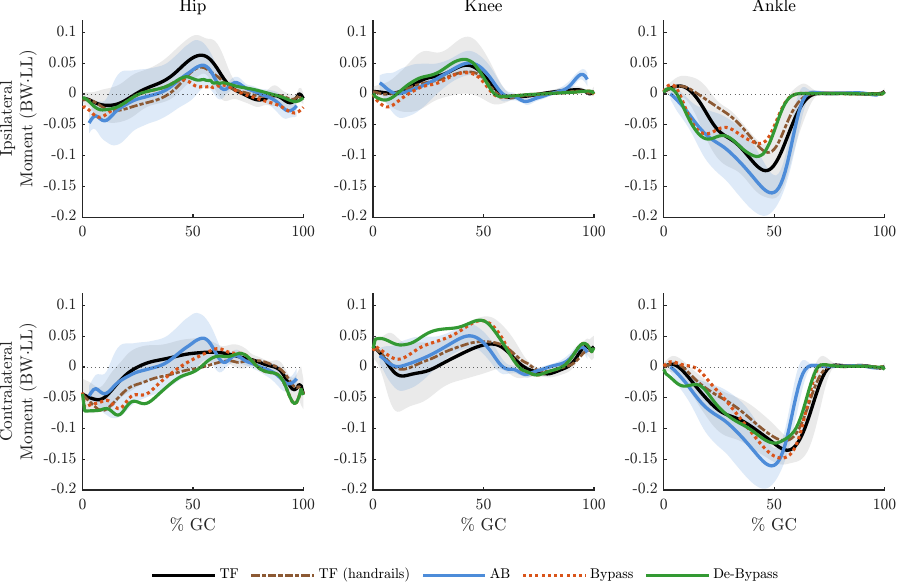}

    \caption{Joint moments of the pilot, measured with the bypass and with the bypass masses removed (same-residual rule, \Cref{sec:compensation}), compared with TF amputees without handrails (mean $\pm$ 2\,SD, $n=12$) and with handrails (mean, $n=6$)~\cite{hood2020kinematic}, and able-bodied adults (mean $\pm$ 2\,SD, $n=10$)~\cite{reznick_lower-limb_2021}. Top: ipsilateral; bottom: contralateral.}

    \label{fig:Fig4_debypass}
\end{figure*}

Removing the bypass masses from the pilot data moved all three ipsilateral joint moments towards the TF group without handrails (\Cref{fig:Fig4_debypass}): the RMSE to the TF mean decreased from 0.020 to 0.015\,BW$\cdot$LL at the hip, from 0.010 to 0.006 at the knee (NRMSE 11.5\,\%, $r^2 = 0.94$) and from 0.030 to 0.028 at the ankle. The de-bypassed ipsilateral hip was closest to the TF group that used handrails and to the AB group (RMSE 0.011 to both vs.\ 0.015 to TF without handrails), whereas the knee and ankle were closer to TF than to AB.

Since the pilot was also supported by a harness and handrails, \Cref{tab:debypass_handrails} compares it with the TF handrail group: de-bypassing improved the agreement at the ipsilateral hip (NRMSE 22.1 to 15.1\,\%) and increased $r^2$ at the ipsilateral knee and contralateral hip, while on the contralateral side the moments moved away from all reference groups.

\begin{table}[t]
\centering
\footnotesize
\setlength{\tabcolsep}{4pt}
\caption{Pilot vs.\ the TF handrail group mean ($n=6$): NRMSE [\%] and $r^2$, bold values show improvement of De-Bypass.}
\label{tab:debypass_handrails}
\begin{tabular}{@{}llcc@{}}
\toprule
Joint & Condition & NRMSE & $r^2$ \\
\midrule

Ipsi.\ hip   & Measured  & 22.1 & 0.473 \\
             & De-bypass & \textbf{15.1} & \textbf{0.723} \\
\addlinespace[2pt]
Ipsi.\ knee  & Measured  & 16.6 & 0.833 \\
             & De-bypass & 20.9 & \textbf{0.950} \\
\addlinespace[2pt]
Ipsi.\ ankle & Measured  & 23.4 & 0.501 \\
             & De-bypass & 27.4 & \textbf{0.515} \\
\addlinespace[2pt]
Cont.\ hip   & Measured  & 18.8 & 0.793 \\
             & De-bypass & 21.8 & \textbf{0.838} \\
\addlinespace[2pt]
Cont.\ knee  & Measured  & 38.7 & 0.764 \\
             & De-bypass & 55.5 & 0.530 \\
\addlinespace[2pt]
Cont.\ ankle & Measured  & 11.9 & 0.970 \\
             & De-bypass & 11.9 & 0.913 \\
\bottomrule
\end{tabular}
\end{table}

\section{Discussion}

Bypass sockets are an essential tool for developing and testing prostheses, but the intact limb and the frame add mass and inertia to the prosthetic side. Using our model we added a virtual bypass to TF data to evaluate the effect of the added bypass masses. The results from our analysis, assuming unchanged kinematics, showed that this is not a small correction: the largest effect was an increased ipsilateral hip extension moment in late swing. We hypothesize this increased moment is needed to decelerate the heavier thigh before heel strike, which reached 79\,\% of the TF peak and 6.9 times the between-subject SD. This result corresponds to previous literature showing that the hip moment is sensitive to the altered mass and inertia of a prosthetic limb~\cite{narang_2016}, thus implying that hip moments measured on a bypass overstate those of TF amputees during swing. Additionally, while the ipsilateral bypass leg is in swing, the extra weight must be carried by the contralateral foot on the ground, and therefore the contralateral hip, knee and ankle moments will also differ. Thus the bypass affects both legs and not only the ipsilateral prosthetic side.

The body is over-determined during gait by the kinematics and GRF, and therefore deciding how to distribute the added or removed bypass masses is a modeling choice ~\cite{kuo1998least, hicks2015model}. The pilot data showed that the vertical GRF increased with added bypass mass at a rate close to its weight, similarly at all three knee heights, whereas the residual did not. We therefore kept the residual unchanged and account for the bypass masses at the feet. The increased mean vertical GRF was roughly equal to the added mass, while any GRF offsets were likely contributed to by changes in handrail or harness support between conditions. Meanwhile, keeping the GRF and CoP unchanged instead altered only the ipsilateral hip moment.

When considering the De-Bypassed results (see \cref{fig:Fig4_debypass}), we find that removing the bypass masses from the pilot data had the effect of shifting all three ipsilateral joint moments closer to the results for TF amputees. This result was most striking at the knee ($r^2 = 0.94$), indicating that part of the difference between bypass and TF gait is due to altered mechanics of the bypass and can be corrected after the experiment (aka De-Bypassed). The De-Bypassed hip moment, however, remained close to the TF participants who used handrails and to AB gait, and the contralateral moments moved away from all reference groups. De-bypassing removes the added masses of the bypass and its resultant mechanics but not the behavior of the user: the pilot walked with harness and handrail support (about 0.27\,BW in the residual), with a contralateral shoe lift, and with the motor control of an able-bodied walker. These factors are not represented by the removed masses, and comparisons with TF data should therefore consider the support used by both groups.

The proposed method uses the same measurements as standard inverse dynamics and has a closed form, so the bypass contribution can be computed for any mass, location and knee offset and reported alongside the measured moments. The whole-body residual provides a direct check of the external support in each trial. Together, these allow bypass studies to report joint moments that are corrected for the bypass mechanics, and to identify which differences from amputee gait remain due to the participant, which may increase the value of bypass testing for prosthesis design and control~\cite{kobayashi2024transfemoral}.

\section{Limitations and Future Work}

Differences in experimental setups and marker sets between laboratories may limit comparison between dataset. Given the participant's limited bypass experience, changes in prosthetic mass and knee height may have acted as mechanical perturbations requiring motor adaptation \cite{Interlimb-Reisman:2005,noble2006adaptation}. The limited number of recorded strides and absence of washout periods may have resulted in incomplete adaptation and carryover effects. Frequent handrail use by the bypass user may have influenced locomotor adaptation \cite{buurke2019handrail}, while fatigue and the support of the harness and handrails, about 0.27\,BW as estimated from the whole-body residual, may have further affected gait biomechanics. In the TF analysis, the kinematics were kept unchanged when the bypass was added, although walking would likely adapt to the added mass and inertia.

Our 2D sagittal plane model leaves out the 3D motion, including that in the frontal plane which is important in amputee gait \cite{harandi2020gait}. Thus, the effect of bypass gait on hip and knee adduction moments, and pelvic obliquity, are not analyzed in this work. Although we provide a proof of concept to De-Bypass data, our model relies on a single pilot subject which limits the generalizability of this prediction. We also did not present a means for compensating for altered knee joint centers between the ipsilateral and contralateral sides, which we aim to explore in future work, and therefore we did not present the full De-Bypass results for the added masses and heights and only used them for our choice of residuals.

Future work will include a larger sample size, and will be validated by 3D inverse dynamics results obtained by gold standard biomechanical tools such as Visual3D. More importantly, design and control of new prosthetic devices will be assessed both for bypass gait and transfemoral amputee gait to assess the specific effects of our method on a specific device or a given controller.

\section{Conclusions}

In this work we presented a method to correct the joint moments of able-bodied individuals walking on a bypass socket by removing the bypass masses while keeping the whole-body residual unchanged. Our sagittal plane model reproduced the published joint moments of a TF dataset, and adding a virtual bypass to these data changed the ipsilateral hip moment in late swing by up to 79\,\% of its peak. In a single able-bodied participant, the ground reaction forces carried the added mass, supporting the same-residual rule. Removing the bypass masses moved all three ipsilateral joint moments closer to those of TF amputees, while the contralateral knee and ankle moments moved away from the reference groups. This demonstrates proof-of-concept that our De-Bypass method can provide a means of estimating TF joint moments during prosthesis use more effectively from bypass gait. We believe this approach can support the increased use of bypass sockets for the evaluation of knee-ankle prostheses.

\section{Acknowledgments}
We would like to thank Rami Yanai, for helping to create a customized bypass for this experiment and to Tom Naamani for his assistance in the lab.

\bibliographystyle{IEEEtran}
\bibliography{sample}

\end{document}